\documentclass[10pt,twocolumn,letterpaper]{article}

\usepackage[pagenumbers]{cvpr}

\usepackage{cuted}

\usepackage{currfile}

\usepackage{caption}

\usepackage{microtype}

\usepackage{colortbl}

\makeatletter
\renewcommand\LenToUnit[1]{\strip@pt\dimexpr(#1)*\p@/\unitlength\relax}
\makeatother
\usepackage{xspace}
\usepackage{booktabs}
\usepackage{multirow}
\usepackage{graphicx}
\usepackage{amsmath,amssymb}
\DeclareMathOperator*{\argmin}{arg\,min}

\newcommand{\method}{IC$^2$\xspace}
\newcommand{\goal}{x_g}
\newcommand{\act}[1]{A^{(#1)}}

\definecolor{cvprblue}{rgb}{0.21,0.49,0.74}
\usepackage{algorithm}
\usepackage{algpseudocode}
\usepackage[pagebackref,breaklinks,colorlinks,allcolors=cvprblue]{hyperref}

\title{\method: Imagine--Compare--Correct Planning with World Models\\for Aerial Image-Goal Navigation}

\author{\textbf{Hong Hong}\textsuperscript{1,2},
\textbf{Feiyu Liao}\textsuperscript{1,2},
\textbf{Haitao Wang}\textsuperscript{1,2},
\textbf{Guowei Zou}\textsuperscript{1,2},
\textbf{Yukun Qian}\textsuperscript{1,2},
\textbf{Hejun Wu}\textsuperscript{1,2}\thanks{Corresponding author}\\
{\normalsize \textsuperscript{1}School of Computer Science and Engineering, Sun Yat-sen University, Guangzhou, China}\\
{\normalsize \textsuperscript{2}Guangdong Key Laboratory of Big Data Analysis and Processing, Guangzhou, China}\\
{\normalsize \{hongh26, liaofy5, zougw, qianyk5\}@mail2.sysu.edu.cn, \{wanght76, wuhejun\}@mail.sysu.edu.cn}
}

\begin{document}
\flushbottom
\maketitle
\begin{abstract}
Aerial image-goal navigation requires a drone to fly to the location where a single goal image was taken.
Existing world-model-based methods imagine the future views of many candidate trajectories, score each one against the goal image, and select the best.
However, this score compresses the visual discrepancy between the imagined view and the goal image into a scalar, discarding the direction in which the trajectory should be corrected.
As a result, these methods must evaluate many candidates to compensate, which leads to heavy computation and high planning latency.
To address this limitation, we propose Imagine--Compare--Correct (\method), which reformulates trajectory planning as discrepancy-guided trajectory correction.
Specifically, \method imagines a trajectory's endpoint view with a frozen world model, and a lightweight comparator predicts a position and heading correction from its discrepancy with the goal image.
This lets \method directly use the directional information in the visual discrepancy to correct the trajectory, with very few world-model rollouts.
Extensive offline and closed-loop simulation experiments show that \method outperforms state-of-the-art methods, improving navigation performance substantially while using more than an order of magnitude fewer world-model rollouts.
\textbf{Project page:} {\urlstyle{same}\url{https://honghongres.github.io/ic2/}}
\end{abstract}

\section{Introduction}
\label{sec:intro}

\begin{figure}[t]
  \centering
  \includegraphics[width=\linewidth]{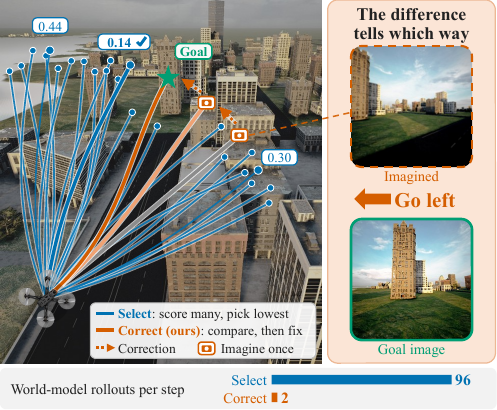}
  \caption{Comparison of selection and correction.
    Even the candidate with the lowest score can end beside the goal.
    \method corrects one trajectory by comparing its imagined endpoint with the goal.}
  \label{fig:teaser}
\end{figure}

In image-goal navigation, an agent must reach the place where a goal image was captured, guided only by its own camera views~\cite{zhu2017target,chaplot2020nts,hahn2021norl,mezghani2022memory}.
The task has also been extended to drones flying in large-scale outdoor environments~\cite{liu2023aerialvln,gao2026openfly,wang2025openuav,lee2025citynav,zhu2026uanwm}.
Conventional methods learn policies that map the current view and the goal image to actions or waypoints~\cite{shah2023gnm,shah2023vint,sridhar2024nomad,gode2025flownav,ren2025navibridger}.
Recent methods instead plan with world models~\cite{ha2018worldmodels,hafner2025dreamerv3,koh2021pathdreamer}.
They imagine the future view of each candidate trajectory, score it against the goal image, and execute the best-scoring one~\cite{bar2025nwm}.
Subsequent work makes the prediction faster and more accurate~\cite{shen2026onestep,yan2026mwm,zhang2026raenwm,zhang2026anwm} and the score more reliable~\cite{zhu2026uanwm}.

Yet all of these methods share the same score-and-select pipeline, which has a core limitation.
The score compresses the visual discrepancy between the imagined view and the goal image into a single scalar.
Selection then compares only these scalars, so the direction in which a trajectory should be corrected is lost.
As shown in \cref{fig:teaser}, these methods recover the missing direction only indirectly, by evaluating many candidates, each requiring its own world-model rollout.
As a result, planning is computationally expensive and slow.

To address this limitation, we reformulate trajectory planning as discrepancy-guided trajectory correction.
This reformulation builds on our key insight that the discrepancy between the imagined endpoint and the goal image already indicates the direction of correction.
In \cref{fig:teaser}, the goal building appears at the left edge of the imagined endpoint view but at the center of the goal image, so the trajectory should be corrected leftward.
Iterative refinement in pose estimation and optical flow follows the same principle, regressing an update from the discrepancy between the current estimate and the observation~\cite{carreira2016ief,li2018deepim,teed2020raft}.
Thus, instead of selecting among many candidates, we directly correct a single trajectory.

Based on this formulation, we propose Imagine--Compare--Correct (\method).
Starting from a straight-flight trajectory, \method uses a frozen world model to imagine the endpoint view of the current trajectory.
A lightweight comparator compares this view with the goal image patch by patch in the latent space of the world model and predicts a position and heading correction.
One or two corrections bring the trajectory close to the goal, so each planning step needs only two world-model rollouts.
Because the comparator takes a specific trajectory as input, the correction can be iterated and also applied to the output of a selection-based planner.
Although it starts from straight flight and evaluates no candidates, \method outperforms all practical selection-based planners in offline planning and closed-loop simulation.

Our main contributions are summarized as follows.
\begin{itemize}
  \item We reformulate trajectory planning with navigation world models as discrepancy-guided correction and propose \method. It reads the direction of correction from the discrepancy between the imagined endpoint and the goal image. It needs only a few corrections of a single trajectory, rather than sampling and selecting among many candidates.
  \item We instantiate \method with a lightweight comparator. It compares the imagined endpoint with the goal image patch by patch in the latent space of a frozen world model, and regresses a position and heading correction. It uses the same data and supervision as standard policies, leaves the world model unchanged, and can also correct the output of a selection-based planner.
  \item Extensive offline and closed-loop simulation experiments show that \method outperforms state-of-the-art methods while using more than an order of magnitude fewer world-model rollouts. Applied to the output of a selection-based planner, the correction also improves its performance.
\end{itemize}

\section{Related Work}
\label{sec:related}

\paragraph{Image-goal navigation.}
Early work studies image-goal navigation indoors with reinforcement learning~\cite{zhu2017target,mezghani2022memory}, topological maps~\cite{chaplot2020nts}, and learning from passive videos~\cite{hahn2021norl}, mostly in simulation~\cite{savva2019habitat}.
General navigation policies trained on cross-embodiment data map the current observation and the goal image directly to actions~\cite{shah2023gnm,shah2023vint,sridhar2024nomad}.
Generative policies produce trajectories by iterative denoising~\cite{chi2023diffusionpolicy,sridhar2024nomad,gode2025flownav,ren2025navibridger}.
Each iteration refines a noisy action sequence and does not examine what the agent would observe after executing the trajectory.
City-scale benchmarks provide training and evaluation data for aerial navigation~\cite{liu2023aerialvln,gao2026openfly,wang2025openuav,lee2025citynav}, and aerial vision-and-language methods extract directional cues from instructions~\cite{zhang2025citynavagent,ning2026lookaside}.
These methods output actions directly and do not predict where a specific trajectory would lead, so they cannot verify or correct it before execution.

\paragraph{World models for navigation.}
World models learn to predict the consequences of actions and have long been used to imagine before acting~\cite{ha2018worldmodels,hafner2020dreamer,hafner2025dreamerv3}.
NWM~\cite{bar2025nwm} predicts the future view after a candidate trajectory and ranks candidates by the similarity of this view to the goal image.
Follow-up work generates the future in a single step~\cite{shen2026onestep}, improves the action consistency of rollouts~\cite{yan2026mwm}, or predicts in a dense visual representation space~\cite{zhang2026raenwm}.
Latent world models build on pretrained vision encoders such as DINO~\cite{zhou2025dinowm,kerssies2026deltaworld,kim2026tokens}.
For aerial scenes, ANWM~\cite{zhang2026anwm} projects past frames into future viewpoints with depth as a geometric prior, and UA-NWM~\cite{zhu2026uanwm} scores candidates with an uncertainty-aware residual.
For planning, these models select from a candidate set or optimize a trajectory, using sampling-based optimizers~\cite{rubinstein1999cem,williams2017mppi,shen2026onestep} or gradients of the score through the world model~\cite{zhou2025dinowm}.
Learned policies can also propose or warm-start the samples of such planners~\cite{wang2020poplin,hansen2022tdmpc}.
In all of these planners, the discrepancy between the imagined view and the goal image is compressed into a scalar score.
The correction direction is recovered only indirectly from this scalar, by sampling or by repeated gradient steps, and each sample or step costs a world-model rollout.

In contrast, \method uses the world model as the basis for correction rather than as a scorer.
Its comparator regresses a trajectory correction directly from the discrepancy, without recovering the direction from a score.
This follows iterative refinement in vision, where IEF, DeepIM, and RAFT compare the current estimate with the observation, regress an update, and repeat~\cite{carreira2016ief,li2018deepim,teed2020raft}.
These methods have a renderer or a pair of real images, and they correct a pose or a flow field.
\method has no renderer and corrects an action sequence.
The frozen world model imagines the outcome of the trajectory, and the corrected trajectory is fed back to it for the next comparison.
\method uses the frozen world model of UA-NWM~\cite{zhu2026uanwm} but needs neither its scorer nor CEM.
Because it changes only how planning is done, it is in principle compatible with work that improves prediction or scoring.

\section{Preliminaries}
\label{sec:prelim}

\paragraph{Task.}
Given a goal image $\goal$, the drone must fly to the pose from which the image was taken.
At time $t$, it observes the last $C=4$ frames $o_{t-3:t}$ and plans an action sequence $A=(a_1,\dots,a_H)$ over $H=8$ steps.
Each action $a_i=(\Delta x_i,\Delta y_i,\Delta z_i,\Delta\psi_i)$ is a waypoint increment in the body frame at time $t$, which we call the planning frame.
Accumulating the increments gives the waypoint positions $p_1,\dots,p_H$ in the planning frame, and we denote the endpoint position and heading of $A$ by $(p_H,\psi_H)$.

\paragraph{Frozen world model.}
We use the deterministic latent world model of UA-NWM~\cite{zhu2026uanwm} and keep it frozen throughout.
It encodes each frame into $N=196$ patch features with a frozen DINOv3 encoder $\phi$~\cite{simeoni2025dinov3}.
It then rolls the actions forward step by step in this feature space and outputs the endpoint feature map after $H$ steps.
We write $\hat z=F(o_{t-3:t},A)$ and call $\hat z$ the \emph{imagined endpoint} of $A$.
One evaluation of $F$ is one rollout, the unit of compute we report.
The goal and current-view features are $z_g=\phi(\goal)$ and $z_t=\phi(o_t)$.

\paragraph{Selection-based planning.}
Existing navigation world models use $F$ as a scorer.
A proposal distribution or a policy provides a finite candidate set $\mathcal{A}$.
Each candidate is rolled out once and scored by a scalar that summarizes the discrepancy between its imagined endpoint and the goal,
\begin{equation}
  s(A) = D\big(F(o_{t-3:t},A),\, z_g\big),
  \label{eq:score}
\end{equation}
where $D$ is the cosine distance between the flattened feature maps for the deterministic baseline (Det.\ Baseline) and the residual energy of the hierarchical error projection (HEP) for UA-NWM.
The planner then returns the candidate with the lowest score,
\begin{equation}
  \hat A = \argmin_{A\in\mathcal{A}} s(A).
  \label{eq:select}
\end{equation}
Ranking applies \cref{eq:select} once to a given candidate set.
CEM~\cite{rubinstein1999cem} uses the score iteratively.
It samples 32 trajectories in each of three rounds, refits the sampling distribution to the best ones, and returns the final mean.
This costs 96 rollouts per planning step.
Both ranking and CEM use only the scalar $s$.

\section{Method}
\label{sec:method}

\begin{figure*}[t]
  \centering
  \includegraphics[width=\textwidth]{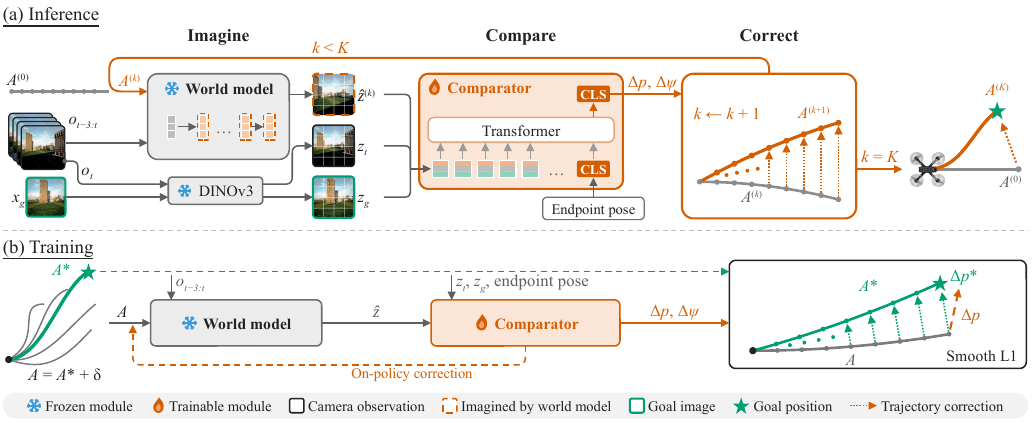}
  \caption{Overview of \method.
    (a) The frozen world model imagines the endpoint $\hat z^{(k)}$ of the current trajectory $\act{k}$.
    The comparator compares it with the goal $z_g$ and the current view $z_t$ patch by patch and predicts a correction $(\Delta p,\Delta\psi)$.
    (b) Candidates perturb the ground-truth trajectory $A^\star$, and the targets come from ground-truth poses only.
    Imagined features are decoded for visualization only.}
  \label{fig:method}
\end{figure*}

\method turns the discrepancy between an imagined endpoint and the goal into a trajectory correction, and repeats this a few times instead of scoring and selecting candidates (\cref{fig:method}).
We first describe the planning loop (\cref{sec:method_icc}), then the comparator that predicts the correction (\cref{sec:method_comparator}), and finally its training (\cref{sec:method_training}).

\subsection{Imagine--Compare--Correct Planning}
\label{sec:method_icc}
\method uses the discrepancy itself rather than the scalar $s$.
Starting from an initial trajectory $\act{0}$, each iteration rolls out the current trajectory once, compares its imagined endpoint with the goal, and corrects it,
\begin{equation}
  \act{k+1} = \act{k} \oplus g\big(\hat z^{(k)}, z_g, z_t, \pi(\act{k})\big),
  \quad 0\le k<K,
  \label{eq:correct}
\end{equation}
where $\hat z^{(k)}=F(o_{t-3:t},\act{k})$ is the imagined endpoint and $g$ is the comparator (\cref{sec:method_comparator}).
The comparator also receives the endpoint pose $\pi(A)=(p_H,\psi_H)$, and $\oplus$ applies the correction described below.
Compared with \cref{eq:select}, there is no candidate set and no $\argmin$.
The planner no longer asks how far a trajectory is from the goal, but which way to move it.

\paragraph{Correction.}
The comparator outputs a translation $\Delta p\in\mathbb{R}^3$ in the endpoint body frame and a heading change $\Delta\psi$.
We rotate $\Delta p$ into the planning frame and spread it linearly over the waypoints,
\begin{equation}
  p_i \leftarrow p_i + \tfrac{i}{H}\, R(\psi_H)\,\Delta p,
  \qquad i=1,\dots,H,
  \label{eq:spread}
\end{equation}
so the endpoint moves by the full correction and the first waypoint by $1/H$ of it.
Offline, $\Delta\psi$ is added to the last step.
In closed loop, where only the first waypoint is executed, it is spread in the same way so the drone starts turning from the first step.
Each action is then clipped to the range used by the CEM sampler.

\paragraph{Initialization and budget.}
By default, $\act{0}$ is straight flight with no turn: level forward motion in the offline tasks, and in closed loop the mean action of the training set, moving forward with a slight ascent.
We use $K=2$ corrections, so one planning step costs two rollouts, against 96 for CEM (\cref{sec:prelim}).
The final trajectory $\act{2}$ is executed without a further rollout.
$\act{0}$ can also be the output of an existing selection-based planner.
The rows marked ``+ corr.'' in \cref{tab:ranking,tab:planning,tab:online} use \method in this way.
They apply one correction to the trajectory chosen by CEM or by ranking, at the cost of one extra rollout.
They are therefore variants of \method, not selection-based planners, and we report them as such.

\subsection{Comparator}
\label{sec:method_comparator}
The comparator $g$ predicts the correction from three feature maps.
It is a small Transformer~\cite{vaswani2017attention}.
Its inputs are the imagined endpoint $\hat z^{(k)}$, the goal $z_g$, and the current view $z_t$.
All three maps lie in the feature space of the frozen encoder $\phi$ and have $N=196$ patches each.
At each patch position, the three features are concatenated and projected to a 256-dimensional token, and a learned positional embedding is added.
The current view $z_t$ anchors the imagined endpoint to what the drone sees now, which helps mainly in closed loop (\cref{tab:ablation}).
A CLS token carries the endpoint pose $\pi(\act{k})$, encoded by a small MLP.
The 197 tokens pass through four pre-norm Transformer encoder layers of width 256 with 8 heads.
A linear head on the output CLS token predicts $\Delta p$, in units of the waypoint spacing, and $\Delta\psi$.
The comparator adds 3.87M parameters to the frozen 115M world model, leaves it unchanged, and does not use the HEP module of UA-NWM.

\subsection{Training}
\label{sec:method_training}
We train the comparator on the training split of AirGoal-10k with the world model frozen (\cref{fig:method}b).
Its only supervision is the ground-truth future trajectory $A^\star$ of each training window, the same signal used to train a standard policy, with no extra data or annotation.

\paragraph{Candidates and targets.}
Each training window contributes eight candidates $A=A^\star+\delta$.
Forty percent shift the ground-truth endpoint by Gaussian noise (standard deviation 6\,m forward and laterally, 4\,m vertically, $15^\circ$ in heading) and spread the shift as in \cref{eq:spread}.
Forty percent are anchor trajectories sampled with the same parameterization as the CEM proposals, and the rest add independent noise to every step of $A^\star$.
The target translation $\Delta p^\star$ is the endpoint shift that, once spread by \cref{eq:spread}, brings the waypoints of $A$ closest to those of $A^\star$ in the least-squares sense.
The target heading change is the difference between the endpoint headings.
Both are expressed in the endpoint body frame of $A$ and supervised with a Smooth~L1 loss.
An auxiliary head, unused by \method at inference, regresses the log ATE of $A$ and thus gives a learned score (\cref{sec:exp_analysis}).

\paragraph{On-policy correction.}
A comparator trained only on sampled candidates never sees its own outputs, so a second correction can undo the first and the ATE oscillates with $K$ (\cref{sec:exp_ablation}).
We therefore correct half of the candidates one or two times with the current comparator, without gradients, before computing their targets.
We roll out the corrected candidates again before updating the comparator.
This keeps the training inputs and targets tied to the corrected trajectories.

\paragraph{Augmentation and schedule.}
Besides the standard window of each trajectory (decision frame 3, goal frame 11), we use three more windows with decision frames 0, 1, and 2.
This quadruples the training data at no labeling cost.
We cache the context, goal, and current-view features once, but roll out the changing candidates during training.
We train for 25{,}000 steps with AdamW~\cite{loshchilov2019adamw} and select the checkpoint with the lowest validation ATE after one correction.

\section{Experiments}
\label{sec:exp}

\subsection{Setup}
\label{sec:exp_setup}

\paragraph{Benchmark and metrics.}
We evaluate on AirGoal-10k~\cite{zhu2026uanwm}, an aerial image-goal navigation benchmark rendered in AirSim scenes from AerialVLN and OpenFly~\cite{shah2017airsim,liu2023aerialvln,gao2026openfly}.
We use three tasks.
In ranking, a planner selects one of 8, 16, or 32 candidate trajectories generated by NoMaD~\cite{sridhar2024nomad}.
In standalone planning, it outputs a trajectory from the observations alone.
In closed-loop navigation, it replans at every step while the simulator moves the camera to each executed waypoint.
Ranking isolates candidate choice, whereas standalone planning also tests the trajectories produced by each planner.
The offline tasks use the 1,000 test cases and report the absolute trajectory error (ATE) and relative pose error (RPE), both normalized by the 5\,m waypoint spacing.
Closed-loop navigation reports the success rate (SR), the oracle success rate (OSR), the success weighted by path length (SPL), and the planning time per step.

\paragraph{Compared methods.}
We compare with five policies (GNM, ViNT, NoMaD, FlowNav, NaviBridger~\cite{shah2023gnm,shah2023vint,sridhar2024nomad,gode2025flownav,ren2025navibridger}) and four navigation world models (NWM, One-Step WM, MWM, RAE-NWM~\cite{bar2025nwm,shen2026onestep,yan2026mwm,zhang2026raenwm}).
We also compare with the two planners that share our world model, the deterministic baseline (Det.\ Baseline) with the cosine scorer and UA-NWM with HEP.
We retrain the nine methods on the AirGoal-10k training split and run Det.\ Baseline and UA-NWM from their released checkpoints.
All methods are evaluated with the same code, and all world-model planners use the CEM of \cref{sec:prelim}.

\paragraph{Closed-loop protocol.}
We build 50 episodes in each of six AirSim scenes, three from AerialVLN and three from OpenFly, for 300 in total.
Goals lie 45--80\,m away, and their direction deviates by $0$--$85^\circ$ from the initial heading.
Every method plans eight waypoints, executes the first one, and replans, for at most 20 steps.
None of the methods predicts when to stop, so all of them use the same stop rule.
From the second step on, the drone stops once the LPIPS~\cite{zhang2018lpips} between its current view and the goal image is at most 0.3.
An episode succeeds if the drone is within 20\,m of the goal when it stops, or after the last step if it never stops.
It fails on a collision.
SPL weights each success by the ratio of the straight-line distance to the flown path length~\cite{anderson2018evaluation}.
OSR instead counts an episode as successful once the drone enters the 20\,m radius at any step, which separates navigation from stopping.
All methods share the same episodes, start images, and random seeds.
Planning time per step is measured on one RTX 4080, including image preprocessing and goal encoding but not rendering.

\paragraph{Implementation.}
\method uses the released Det.\ Baseline checkpoint, the deterministic world model of UA-NWM, as its frozen world model.
The comparator uses the same training split and supervision as the policy baselines.
We use $K=2$ corrections, which ties with $K=3$ for the lowest validation ATE and needs one rollout fewer.

\subsection{Offline Experiments}
\label{sec:exp_offline}
\begin{table}[t]
  \centering
  \footnotesize
  \setlength{\tabcolsep}{3.2pt}
  \begin{tabular}{lcccccc}
    \toprule
    \multirow{2}{*}{Methods} & \multicolumn{2}{c}{8 Candidates} & \multicolumn{2}{c}{16 Candidates} & \multicolumn{2}{c}{32 Candidates} \\
    \cmidrule(lr){2-3}\cmidrule(lr){4-5}\cmidrule(lr){6-7}
    & ATE$\downarrow$ & RPE$\downarrow$ & ATE$\downarrow$ & RPE$\downarrow$ & ATE$\downarrow$ & RPE$\downarrow$ \\
    \midrule
    \emph{Random Selection} & 1.78 & 0.48 & 1.78 & 0.48 & 1.78 & 0.48 \\
    \midrule
    \multicolumn{7}{c}{\emph{Selection with World Models}} \\
    \midrule
    NWM~\cite{bar2025nwm}              & 1.51 & 0.41 & 1.42 & 0.39 & 1.35 & 0.37 \\
    One-Step WM~\cite{shen2026onestep} & 1.44 & 0.39 & 1.39 & 0.38 & 1.33 & 0.36 \\
    MWM~\cite{yan2026mwm}              & 1.45 & 0.40 & 1.40 & 0.38 & 1.35 & 0.37 \\
    RAE-NWM~\cite{zhang2026raenwm}     & 1.46 & 0.40 & 1.37 & 0.37 & 1.30 & 0.36 \\
    Det.\ Baseline~\cite{zhu2026uanwm} & 1.38 & 0.38 & 1.32 & 0.36 & 1.25 & 0.34 \\
    UA-NWM~\cite{zhu2026uanwm}         & 1.26 & 0.35 & 1.18 & 0.33 & 1.11 & \underline{0.31} \\
    \midrule
    \multicolumn{7}{c}{\emph{Correction with World Models (Ours)}} \\
    \midrule
    \rowcolor{gray!15} Det.\ Baseline + corr. & \textbf{0.94} & \textbf{0.29} & \textbf{0.92} & \textbf{0.28} & \textbf{0.91} & \textbf{0.27} \\
    \rowcolor{gray!15} \method               & \underline{0.97} & \underline{0.32} & \underline{0.97} & \underline{0.32} & \underline{0.97} & 0.32 \\
    \midrule
    \emph{Oracle Selection} & 0.90 & 0.26 & 0.76 & 0.22 & 0.63 & 0.19 \\
    \bottomrule
  \end{tabular}
  \caption{Comparison on the trajectory ranking task of AirGoal-10k.
    ``+ corr.'' corrects the selected candidate once.
    Bold and underline mark the best and second best, excluding Oracle Selection.}
  \label{tab:ranking}
\end{table}

\begin{table*}[t]
  \centering
  \small
  \begin{minipage}[b]{0.49\textwidth}
    \centering
    \setlength{\tabcolsep}{7pt}
    \begin{tabular}{lccc}
      \toprule
      Methods & ATE$\downarrow$ & RPE$\downarrow$ & Rollouts \\
      \midrule
      \multicolumn{4}{c}{\emph{Policy-based Methods}} \\
      \midrule
      GNM~\cite{shah2023gnm}                  & 1.33 & 0.36 & -- \\
      ViNT~\cite{shah2023vint}                & 1.50 & 0.41 & -- \\
      NoMaD~\cite{sridhar2024nomad}           & 1.86 & 0.51 & -- \\
      FlowNav~\cite{gode2025flownav}          & 1.81 & 0.50 & -- \\
      NaviBridger~\cite{ren2025navibridger}   & 1.82 & 0.51 & -- \\
      \midrule
      \multicolumn{4}{c}{\emph{Selection with World Models}} \\
      \midrule
      NWM~\cite{bar2025nwm}                  & 1.39 & 0.39 & 96 \\
      One-Step WM~\cite{shen2026onestep}      & 1.44 & 0.40 & 96 \\
      MWM~\cite{yan2026mwm}                  & 1.40 & 0.39 & 96 \\
      RAE-NWM~\cite{zhang2026raenwm}         & 1.46 & 0.42 & 96 \\
      Det.\ Baseline~\cite{zhu2026uanwm}      & 1.26 & 0.35 & 96 \\
      UA-NWM~\cite{zhu2026uanwm}              & 1.22 & 0.33 & 96 \\
      \midrule
      \multicolumn{4}{c}{\emph{Correction with World Models (Ours)}} \\
      \midrule
      \rowcolor{gray!15} Det.\ Baseline + corr. & \textbf{0.93} & \textbf{0.28} & 97 \\
      \rowcolor{gray!15} \method                & \underline{0.97} & \underline{0.32} & 2 \\
      \bottomrule
    \end{tabular}
  \end{minipage}\hfill
  \begin{minipage}[b]{0.49\textwidth}
    \centering
    \setlength{\tabcolsep}{3.5pt}
    \begin{tabular}{lcccc}
      \toprule
      Methods & SR$\uparrow$ & OSR$\uparrow$ & SPL$\uparrow$ & Time/Step$\downarrow$ \\
      \midrule
      \multicolumn{5}{c}{\emph{Policy-based Methods}} \\
      \midrule
      GNM~\cite{shah2023gnm}                  & 5.7  & 45.7 & 5.5  & 9.5\,ms \\
      ViNT~\cite{shah2023vint}                & 12.3 & 54.7 & 11.9 & 12.5\,ms \\
      NoMaD~\cite{sridhar2024nomad}           & 9.0  & 50.7 & 8.8  & 31.7\,ms \\
      FlowNav~\cite{gode2025flownav}          & 4.3  & 47.7 & 4.2  & 30.6\,ms \\
      NaviBridger~\cite{ren2025navibridger}   & 5.3  & 41.0 & 5.3  & 77.9\,ms \\
      \midrule
      \multicolumn{5}{c}{\emph{Selection with World Models}} \\
      \midrule
      NWM~\cite{bar2025nwm}                   & \underline{19.0} & 67.3 & 15.7 & 80.5\,s \\
      One-Step WM~\cite{shen2026onestep}      & 13.0 & 58.7 & 12.3 & 1.12\,s \\
      MWM~\cite{yan2026mwm}                   & 12.3 & 59.0 & 11.2 & 39.5\,s \\
      RAE-NWM~\cite{zhang2026raenwm}          & 11.7 & 58.7 & 10.5 & 148.6\,s \\
      Det.\ Baseline~\cite{zhu2026uanwm}      & 11.0 & 58.3 & 9.9  & 240\,ms \\
      UA-NWM~\cite{zhu2026uanwm}              & 9.3  & 59.7 & 8.6  & 261\,ms \\
      \midrule
      \multicolumn{5}{c}{\emph{Correction with World Models (Ours)}} \\
      \midrule
      \rowcolor{gray!15} Det.\ Baseline + corr. & 17.0 & \underline{75.3} & \underline{16.5} & 254\,ms \\
      \rowcolor{gray!15} \method                & \textbf{26.0} & \textbf{79.3} & \textbf{25.3} & 54\,ms \\
      \bottomrule
    \end{tabular}
  \end{minipage}
  \\[2pt]
  \begin{minipage}[t]{0.49\textwidth}
    \caption{Comparison on the standalone planning task of AirGoal-10k.
      ``+ corr.'' corrects the CEM output once.
      Rollouts: world-model rollouts per case.
      Bold and underline mark the best and second best.}
    \label{tab:planning}
  \end{minipage}\hfill
  \begin{minipage}[t]{0.49\textwidth}
    \caption{Comparison on closed-loop navigation (300 episodes, \%).
      SR and SPL use the LPIPS stop rule, and OSR counts entering the 20\,m radius.
      Bold and underline mark the best and second best.}
    \label{tab:online}
  \end{minipage}
\end{table*}

\begin{figure}[!t]
  \centering
  \includegraphics[width=\linewidth]{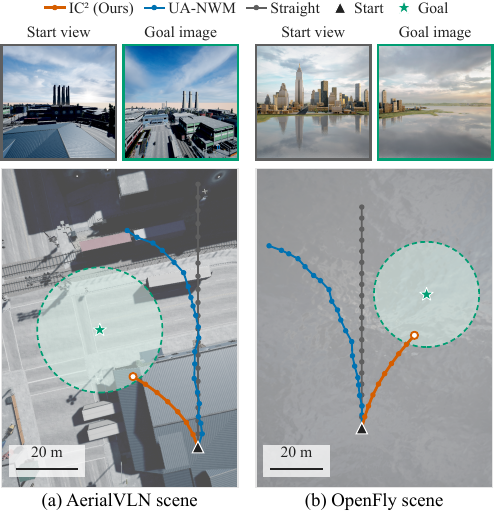}
  \caption{Closed-loop flights to two goals that require a large turn, where only \method reaches the goal.
    The shaded circle is the 20\,m goal radius, and each trajectory ends where it first enters the circle.}
  \label{fig:online}
\end{figure}

\begin{figure}[!tb]
  \centering
  \includegraphics[width=\linewidth]{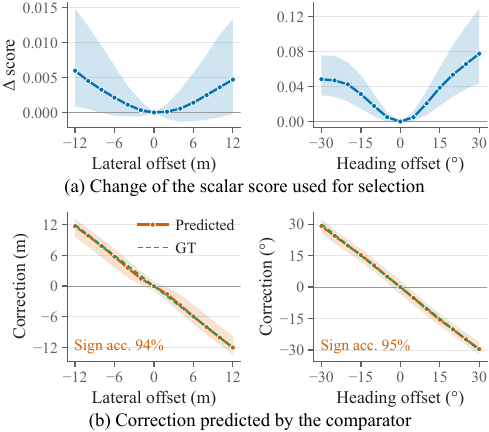}
  \caption{The discrepancy carries direction; a scalar score does not.
    We shift the ground-truth endpoint laterally (left) or rotate its heading (right).
    Lines: median; shading: interquartile range.}
  \label{fig:direction}
\end{figure}

\paragraph{Trajectory ranking.}
As shown in \cref{tab:ranking}, \method achieves a lower ATE than all practical selection-based planners at every candidate-set size, although it never uses the candidates.
Correction can also complement a selection-based planner and further improve it.
Correcting the candidate selected by Det.\ Baseline lowers its error for every set size.

\paragraph{Standalone planning.}
As shown in \cref{tab:planning}, \method achieves a lower ATE than all selection-based planners and policies, while using 2 rollouts per case instead of 96.
Correcting the CEM output of Det.\ Baseline gives a slightly lower ATE, but it still requires the full CEM search.
This suggests that most of the accuracy comes from correction, and selection can be dropped at a small cost.

\subsection{Closed-Loop Navigation}
\label{sec:exp_online}
\begin{figure*}[!t]
  \centering
  \includegraphics[width=\textwidth]{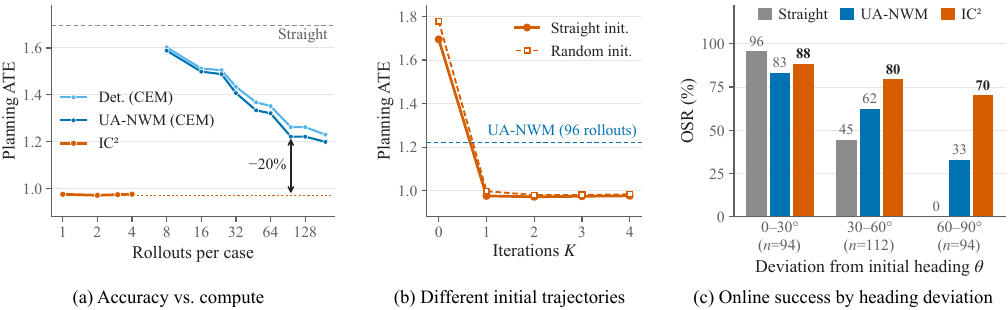}
  \caption{Analysis of compute, initialization, and goal bearing.
    (a) CEM at its best setting for each rollout budget, and \method with $K=1$--$4$.
    (b) Random init.\ starts from each of the 32 NoMaD candidates of a case and averages the results.
    (c) Closed-loop OSR grouped by the goal deviation $\theta$.}
  \label{fig:analysis}
\end{figure*}

As shown in \cref{tab:online}, \method achieves the highest SR, OSR, and SPL in closed-loop navigation.
It outperforms UA-NWM, which selects with the same world model, by a clear margin.
Both the SR and OSR differences are significant under a paired sign test over episodes ($p<0.0001$).
Correcting the CEM output of Det.\ Baseline also raises its success rates substantially, so the benefit of correction carries over to closed loop.
\Cref{fig:online} shows two episodes with large turns, in which UA-NWM under-turns or turns the wrong way while \method reaches the goal.

SR is far below OSR for every method, because the shared LPIPS stop rule often fails to stop the drone at the goal.
For \method, 84\% of the failed episodes stop too early or fail to stop inside the goal radius (see the supplementary material).

\method plans about $5\times$ faster per step than UA-NWM, although it uses $48\times$ fewer rollouts.
The speedup is smaller than the rollout ratio because of fixed costs, namely DINOv3 encoding of the context frames and the goal, and the comparator itself.

\subsection{Analysis}
\label{sec:exp_analysis}
\begin{figure*}[!t]
  \centering
  \includegraphics[width=\textwidth]{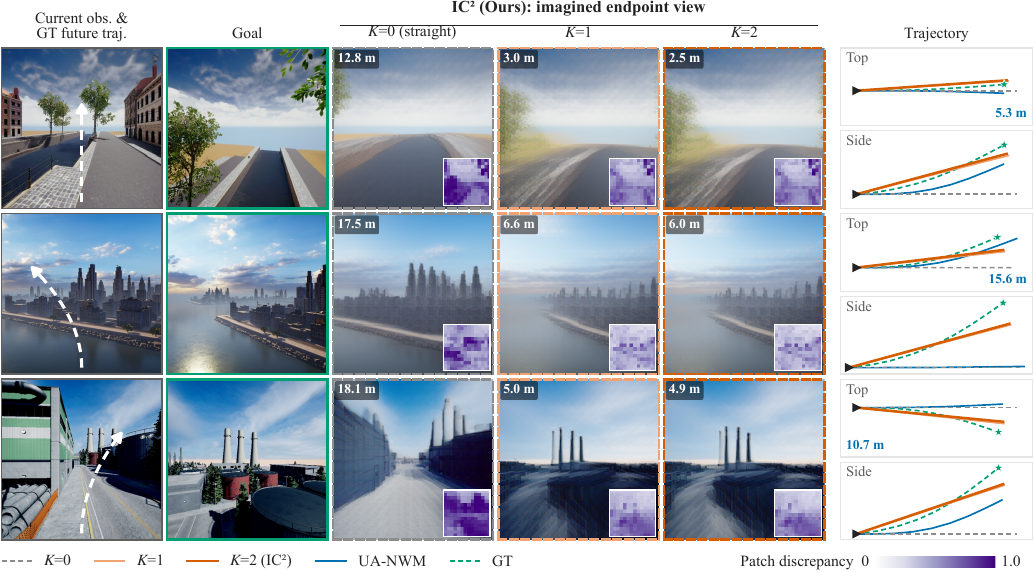}
  \caption{Iterative correction on three test cases.
    Insets: per-patch discrepancy to the goal.
    Numbers give the endpoint error in meters of \method (white) and of UA-NWM with 96 rollouts (blue).
    Imagined features are decoded with RAEv2 for visualization only.}
  \label{fig:correction}
\end{figure*}

\begin{figure*}[!t]
  \centering
  \includegraphics[width=\textwidth]{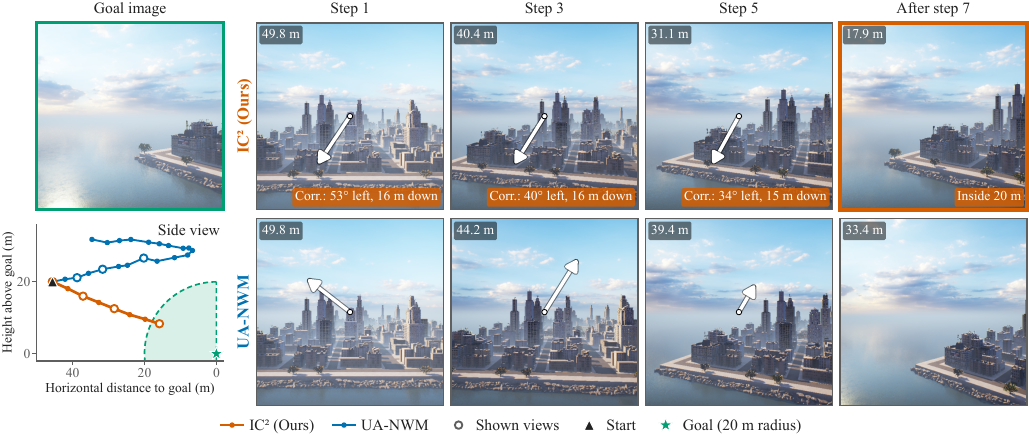}
  \caption{Closed-loop episode with the goal $65^\circ$ left of the initial heading and below the start.
    Arrows show 3D action directions; labels show the first correction.
    Shading marks the 20\,m goal radius.
    Corner numbers give the distance to the goal.}
  \label{fig:closedloop}
\end{figure*}

\paragraph{Direction of the discrepancy.}
As shown in \cref{fig:direction}, a single evaluation of the scalar score cannot tell which way a trajectory is off, whereas the comparator can.
We shift the endpoint of each ground-truth test trajectory laterally or rotate its final heading.
The cosine-distance score of \cref{eq:score} rises on both sides of zero and thus gives no direction.
The comparator instead predicts a signed correction that closely follows the required one.
Sign acc.\ in \cref{fig:direction}b is the fraction of cases with the correct predicted sign, for lateral offsets of at least 4\,m and heading offsets of at least $10^\circ$.

\paragraph{Learned score.}
Correction also outperforms selection by a score learned from the same supervision, namely the auxiliary head of the comparator.
Selecting the best of 32 candidates with it gives a test ATE of 1.023, against 0.972 for \method with 2 instead of 32 rollouts.
Correcting its choice twice lowers the ATE to 0.885.

\paragraph{Scaling CEM.}
As shown in \cref{fig:analysis}a, more compute does not close the gap between CEM and \method.
We sweep the number of CEM samples and rounds up to twice the default budget.
With either scorer, the ATE flattens well above that of \method.

\paragraph{Initialization.}
As shown in \cref{fig:analysis}b, \method does not depend on starting from straight flight.
We instead start from each of the 32 NoMaD candidates of a test case and average the results.
Two corrections reach almost the same ATE as from straight flight, which is simply the cheapest starting point.

\paragraph{Goal bearing.}
As shown in \cref{fig:analysis}c, the gain of \method is largest for goals that require turning.
We group the episodes by the deviation $\theta$ of the goal direction from the initial heading.
For $\theta>60^\circ$, straight flight never reaches the goal, and \method roughly doubles the OSR of UA-NWM.
This gain therefore does not come from the initialization.
For $\theta<30^\circ$, straight flight is already near optimal, and \method stays several points below it.

\begin{table}[!t]
  \centering
  \small
  \renewcommand{\arraystretch}{1.5}
  \setlength{\tabcolsep}{3pt}
  \begin{tabular}{lccccc}
    \toprule
    \multirow{2}{*}{Settings} & Val & \multicolumn{2}{c}{Test} & \multicolumn{2}{c}{Closed loop} \\
    \cmidrule(lr){2-2}\cmidrule(lr){3-4}\cmidrule(lr){5-6}
    & ATE$\downarrow$ & ATE$\downarrow$ & RPE$\downarrow$ & SR$\uparrow$ & OSR$\uparrow$ \\
    \midrule
    \multicolumn{6}{c}{\emph{Components}} \\
    \midrule
    w/o imagined endpoint $\hat z^{(k)}$ & 0.862 & 1.102 & 0.350 & 16.0 & 65.3 \\
    w/o current view $z_t$         & 0.717 & 0.978 & 0.322 & 19.7 & 75.7 \\
    w/o on-policy correction       & 0.736 & 1.036 & 0.327 & 21.7 & 75.3 \\
    w/o multi-window aug.          & 0.753 & 1.044 & 0.327 & 19.0 & 77.7 \\
    \midrule
    \multicolumn{6}{c}{\emph{Number of corrections}} \\
    \midrule
    $K=0$ & 1.654 & 1.695 & 0.470 & 5.0  & 46.7 \\
    $K=1$ & 0.715 & 0.976 & 0.323 & 23.0 & 79.0 \\
    $K=3$ & \textbf{0.703} & 0.974 & \textbf{0.320} & 23.0 & 78.7 \\
    $K=4$ & 0.704 & 0.976 & \textbf{0.320} & 23.3 & 78.0 \\
    \midrule
    \rowcolor{gray!15} \method (full, $K=2$) & \textbf{0.703} & \textbf{0.972} & 0.321 & \textbf{26.0} & \textbf{79.3} \\
    \bottomrule
  \end{tabular}
  \caption{Ablation on the comparator components and the number of corrections $K$, from straight flight with $K=2$ unless noted.
    SR and OSR (\%) use the 300 episodes of \cref{tab:online}.}
  \label{tab:ablation}
\end{table}

\raggedbottom
\paragraph{Qualitative results.}
\Cref{fig:correction} compares \method with UA-NWM, which selects with the same world model, on three test cases that require flying straight, turning left, and turning right.
The current observation and goal remain fixed within each case, so the sequence isolates the effect of updating the trajectory.
The trajectory views show these updates in horizontal and vertical coordinates.
The decoded views visualize the latent predictions; planning operates on the features.
At $K=0$, the imagined view of straight flight shows the goal structures off to one side or too far away, and the discrepancy concentrates on these structures.
After one correction, the imagined view already resembles the goal, and the final endpoint errors are below those of UA-NWM.
In the closed-loop episode of \cref{fig:closedloop}, both methods turn toward the goal, but UA-NWM stays 20--32\,m above it and passes over the goal radius.
The first correction of \method instead asks for a descent of 12--17\,m at every step.
The side view separates horizontal progress from changes in altitude, making the height difference visible.

\subsection{Ablation Studies}
\label{sec:exp_ablation}

\paragraph{Components of the comparator.}
As shown in \cref{tab:ablation}, removing any component raises the offline error and lowers both closed-loop success rates.
Removing the imagined endpoint $\hat z^{(k)}$ causes the largest drop in every column.
This suggests that the comparator needs the imagined endpoint of the trajectory being corrected, not only what the drone sees now.
Without on-policy correction, a second correction already increases the error, and further corrections oscillate (see the supplementary material).
Removing the current view $z_t$ mainly lowers the closed-loop success rates.

\paragraph{Number of corrections.}
As shown in \cref{tab:ablation}, the first correction brings almost all of the gain, and further corrections change the closed-loop results by only a few points.

\section{Conclusion}
\label{sec:conclusion}

We presented \method, which reformulates trajectory planning for aerial image-goal navigation as discrepancy-guided trajectory correction.
A lightweight comparator turns the discrepancy between the endpoint imagined by a frozen world model and the goal image into a position and heading correction.
Across offline planning and closed-loop simulation, \method outperforms state-of-the-art methods while needing more than an order of magnitude fewer rollouts.
Our analysis suggests that a score tells how far the imagined endpoint is from the goal, whereas the discrepancy also tells which way to correct it.
\method does not decide when to stop, has no obstacle avoidance, and is tested only in simulated scenes shared with training.

\section*{LLM Usage Statement}
We used OpenAI's ChatGPT to assist with language editing, code refinement, experimental analysis, and figure preparation, as well as to obtain reviewer-style feedback on the manuscript.
No AI tools were used to generate research ideas, conclusions, citations, or datasets.
All AI-assisted content was carefully reviewed and verified by the authors, who take full responsibility for the final manuscript.

\nocite{ho2020ddpm,hu2022lora,lipman2023flowmatching,oquab2024dinov2,singh2026raev2,song2021ddim,yang2024depthanythingv2}
{
    \small
    \bibliographystyle{ieeenat_fullname}
    \bibliography{main}
}

\clearpage
\setcounter{figure}{0}
\setcounter{table}{0}
\setcounter{equation}{0}
\setcounter{algorithm}{0}
\renewcommand{\thefigure}{S\arabic{figure}}
\renewcommand{\thetable}{S\arabic{table}}
\renewcommand{\theequation}{S\arabic{equation}}
\renewcommand{\thealgorithm}{S\arabic{algorithm}}
\renewcommand{\theHfigure}{S\arabic{figure}}
\renewcommand{\theHtable}{S\arabic{table}}
\renewcommand{\theHequation}{S\arabic{equation}}
\providecommand{\theHalgorithm}{}
\renewcommand{\theHalgorithm}{S\arabic{algorithm}}
\makeatletter
\setlength{\@fptop}{0pt}
\setlength{\@fpsep}{16pt}
\setlength{\@fpbot}{0pt plus 1fil}
\setlength{\@dblfptop}{0pt}
\setlength{\@dblfpsep}{16pt}
\setlength{\@dblfpbot}{0pt plus 1fil}
\makeatother
\maketitlesupplementary

\appendix

\noindent
This supplementary material provides implementation details (\cref{sec:supp_method}), the benchmarks and protocols (\cref{sec:supp_benchmark}), and the implementation of the compared methods (\cref{sec:supp_baselines}).
It then gives additional quantitative results (\cref{sec:supp_quant}), additional qualitative results (\cref{sec:supp_qual}), and a discussion of limitations and future work (\cref{sec:supp_limitations}).
Citations refer to the reference list of the main paper.

\section{Method and Training Details}
\label{sec:supp_method}
This section complements \cref{sec:method} with the details needed to reimplement the comparator, its training, and its use at inference.

\subsection{Comparator Architecture}
\label{sec:supp_arch}
\Cref{tab:supp_arch} lists the layers of the comparator described in \cref{sec:method_comparator}.
The goal and the current view are encoded once per planning step by the frozen DINOv3 encoder.
The imagined endpoint is the output of the rollout, so no image is encoded twice.
Each patch feature is $\ell_2$-normalized before concatenation.
The endpoint pose $\pi(A)$ enters as the 5-vector $\big(p_H/(H\cdot 5\,\mathrm{m}), \sin\psi_H, \cos\psi_H\big)$ in the planning frame, \ie, the position is divided by the nominal trajectory length.
The head outputs $\Delta p$ and $\Delta\psi$, together with one auxiliary output that is used only during training (\cref{sec:supp_targets}).

\begin{table}[H]
  \centering
  \small
  \footnotesize
  \begin{tabular}{@{}p{0.2\linewidth}p{0.74\linewidth}@{}}
    \toprule
    Stage & Layer \\
    \midrule
    Patch tokens & concat$[z_{g,i}, \hat z^{(k)}_i, z_{t,i}]\in\mathbb{R}^{3D}$ $\to$ Linear$(3D, d)$ + learned position embedding \\
    Pose token & learned CLS $+$ MLP$(5\to d\to d)$ with GELU on $\pi(A)$ \\
    Encoder & $4\times$ pre-norm Transformer encoder layer: 8 heads, FFN width $4d$, GELU, no dropout \\
    Head & LayerNorm $\to$ Linear$(d, 5)$ on the CLS token: $\Delta p$ (3), $\Delta\psi$ (1), auxiliary output (1) \\
    \bottomrule
  \end{tabular}
  \caption{Comparator architecture. $N=196$ patches, $D=768$ (DINOv3), $d=256$.}
  \label{tab:supp_arch}
\end{table}

\subsection{Training Targets}
\label{sec:supp_targets}
This subsection defines the targets of \cref{sec:method_training} and the auxiliary target.
Let $p_1,\dots,p_H$ be the waypoints of a candidate $A$ and $p^\star_1,\dots,p^\star_H$ those of the ground truth $A^\star$, both in the planning frame.
By \cref{eq:spread}, an endpoint shift $d$ moves waypoint $i$ by $w_i d$, with $w_i=i/H$.
The shift that minimizes $\sum_i \| p_i + w_i d - p^\star_i \|^2$ is
\begin{equation}
  d^\star = \frac{\sum_{i=1}^{H} w_i\,(p^\star_i - p_i)}{\sum_{i=1}^{H} w_i^2}.
  \label{eq:supp_target}
\end{equation}
We rotate it into the endpoint body frame of $A$, $\Delta p^\star = R(\psi_H)^{\top} d^\star$, and express it in units of the 5\,m waypoint spacing.
The heading target is $\Delta\psi^\star = \mathrm{wrap}(\psi^\star_H - \psi_H)$, where $\mathrm{wrap}$ maps an angle to $(-\pi, \pi]$.
The auxiliary target is $\log(\mathrm{ATE}(A) + 0.05)$, where the ATE of $A$ against $A^\star$ is in units of the waypoint spacing.
It serves only as auxiliary supervision, and \method does not use the auxiliary output at inference.
A candidate on the ground truth receives zero translation and heading targets, and a straight-flight candidate receives the shift that bends it toward the ground truth.

\subsection{Candidate Construction}
\label{sec:supp_candidates}
\Cref{sec:method_training} gives the three candidate families and their shares, and we give their parameters here.
Each training window contributes eight candidates.
\emph{Endpoint perturbation} (40\%) applies the endpoint noise of \cref{sec:method_training} and adds Gaussian noise of 0.05 waypoint spacings to the displacement of each step.
\emph{Anchor trajectories} (40\%) use the parameterization of the CEM proposals, with the direction deviating from the current heading by at most $85^\circ$.
They cover what a planner proposes, including trajectories that turn away from the goal.
\emph{Per-step noise} (20\%) perturbs every step of $A^\star$ with Gaussian noise of 0.15 waypoint spacings in position and $5^\circ$ in heading.
The first family teaches the comparator large, structured corrections, and the third teaches it to leave a nearly correct trajectory almost unchanged.

\subsection{Loss and On-Policy Correction}
\label{sec:supp_loss}
This subsection gives the loss and the on-policy correction of \cref{sec:method_training}.
The loss is
\begin{equation}
  \begin{aligned}
  \mathcal{L} = {}& \mathrm{SL1}_{1.0}(\Delta p, \Delta p^\star) + 0.5\,\mathrm{SL1}_{0.2}(\Delta\psi, \Delta\psi^\star) \\
                 & + 0.5\,\big(c - \log(\mathrm{ATE}(A)+0.05)\big)^2,
  \end{aligned}
  \label{eq:supp_loss}
\end{equation}
where $\mathrm{SL1}_\beta$ is the Smooth L1 loss with threshold $\beta$, $\Delta\psi$ is in radians, and $c$ is the auxiliary output.
On-policy correction starts after the first 1{,}000 training steps.
From then on, each candidate is corrected with probability 0.5 by the current comparator, without gradients, before its targets are computed.
The number of these corrections is one or two and is drawn once per batch.
This exposes the comparator to its own outputs, which is what it sees from the second iteration of \cref{eq:correct} onward.
\Cref{alg:supp_train} summarizes one training step, and \cref{sec:supp_ablation} shows that repeated correction oscillates without on-policy correction.

\begin{algorithm}[t]
  \caption{One training step of the comparator $g$. The encoder and the world model $F$ stay frozen.}
  \label{alg:supp_train}
  \small
  \begin{algorithmic}[1]
    \State Sample 16 training trajectories and one of the four windows of each (\cref{sec:supp_schedule})
    \State Sample 8 candidates $A$ per window (\cref{sec:supp_candidates})
    \If{step $>1{,}000$}
      \State With probability 0.5 per candidate, apply $A \leftarrow A \oplus g\big(F(o_{t-3:t},A), z_g, z_t, \pi(A)\big)$ once or twice, without gradients
    \EndIf
    \State Imagine $\hat z = F(o_{t-3:t}, A)$ for every candidate
    \State Compute $\Delta p^\star$, $\Delta\psi^\star$ (\cref{eq:supp_target}) and the auxiliary target from $A$ and $A^\star$
    \State Predict $\Delta p$, $\Delta\psi$, $c$ with $g\big(\hat z, z_g, z_t, \pi(A)\big)$
    \State Update $g$ with $\mathcal{L}$ (\cref{eq:supp_loss}), clipping the gradient norm at 1.0
  \end{algorithmic}
\end{algorithm}

\subsection{Augmentation and Schedule}
\label{sec:supp_schedule}
This subsection gives the windows and the schedule of \cref{sec:method_training}.
Each training trajectory provides four windows whose decision frames are frames 0, 1, 2, and 3, and the goal is always the frame eight steps after the decision frame.
Context frames before frame 0 repeat frame 0, and their actions are zero.
Because the encoder and the world model are frozen, we cache the encoded context, goal, and current-view features once (about 25\,GB).
The candidates change at every step, so the frozen world model rolls them out during training.
We use AdamW~\cite{loshchilov2019adamw} with a learning rate of $3\times10^{-4}$, a weight decay of 0.05, and 500 warm-up steps.
The learning rate then decays with a cosine schedule to 2\% of the peak, and gradients are clipped at norm 1.0.
Each step uses 16 trajectories with 8 candidates each, in bf16, for 25{,}000 steps.
Every 1{,}000 steps, we evaluate on 512 validation trajectories with four fixed candidates each, drawn from the same three families.
We keep the checkpoint with the lowest ATE after one correction.
Training takes about 75 minutes on one RTX 4080.
\Cref{tab:ablation} reports the results for different numbers of corrections $K$.

\subsection{Inference}
\label{sec:supp_inference}
As in \cref{sec:method_icc}, at each closed-loop step, \method encodes the four context frames and the goal image, runs two rollouts and corrections, executes the first waypoint, and replans.
The ``+ corr.'' rows apply one correction to the selected candidate in ranking, to the CEM output in standalone planning, and to the CEM plan at every closed-loop step.
In ranking, the corrected trajectory is therefore in general not one of the candidates.

\subsection{Visualization of Imagined Endpoints}
\label{sec:supp_decode}
\method plans entirely in the DINOv3 feature space and never decodes its imagined endpoints.
For \cref{fig:teaser,fig:method,fig:correction} and the figures in \cref{sec:supp_qual}, we decode the imagined features with the RAEv2 decoder~\cite{singh2026raev2} that was fine-tuned on AirGoal-10k and released with UA-NWM~\cite{zhu2026uanwm}.
The decoded images can be blurry or shifted in color and do not show all the information in the features.
The per-patch discrepancy in \cref{fig:correction} is the cosine distance between the imagined endpoint and goal features at each patch.

\section{Benchmarks and Protocols}
\label{sec:supp_benchmark}
This section details the offline tasks and the closed-loop protocol summarized in \cref{sec:exp_setup}.

\subsection{Offline Tasks}
\label{sec:supp_offline}
This subsection details the two offline tasks of \cref{sec:exp_setup}.
Both use the 1{,}000 test cases of AirGoal-10k.
Each case provides four context frames and a goal image, and the output is an eight-step trajectory.
In ranking, each case stores 32 candidates generated by NoMaD, and the settings with 8 and 16 candidates use the first 8 and 16 of them.
All world-model planners score the same candidates.
Oracle Selection picks the candidate with the lowest ATE against the ground truth and reports its ATE and RPE.
Random Selection reports the expected error of a uniformly random pick, \ie, the mean ATE and RPE over the candidate set.
In standalone planning, all world-model planners use the same CEM, which samples anchor trajectories that deviate from the current heading by at most $85^\circ$.
It runs three rounds of 32 samples with 16 elites, or 96 rollouts per case, and returns the mean of the final distribution.
The policies output their trajectories directly.
ATE is the root-mean-square error of the waypoint positions, and RPE is that of the displacements between consecutive waypoints.
Both are divided by the 5\,m waypoint spacing.

\subsection{AirGoal-10k Scenes}
\label{sec:supp_scenes}
AirGoal-10k does not label the scene of each trajectory.
We recover the scenes by re-rendering the test trajectories in each available AirSim scene and matching the renders to the dataset images (\cref{tab:supp_scenes}).
The two parts of the dataset use different cameras.
The AerialVLN part renders a square image with a $90^\circ$ field of view.
The OpenFly part renders a 16:9 image with a $90^\circ$ horizontal field of view and takes its central square, an effective field of view of about $58.7^\circ$.
The closed-loop evaluation renders each scene with the camera of its source.
We exclude env\_3 because its coordinates are scaled by about 3.5, so a nominal 5\,m step moves the camera by about 17\,m.

\begin{table}[!t]
  \centering
  \small
  \footnotesize
  \setlength{\tabcolsep}{3pt}
  \begin{tabular}{@{}llrl@{}}
    \toprule
    Scene & Source & Share & Description \\
    \midrule
    env\_3  & AerialVLN & 4\%    & high-rise city (scaled, not used) \\
    env\_4  & AerialVLN & 21.5\% & high-rise city, high start \\
    env\_10 & AerialVLN & 13\%   & low industrial blocks, low start \\
    env\_14 & AerialVLN & 6.5\%  & dense high-rise city \\
    env\_16 & OpenFly   & 16.5\% & coastal city \\
    env\_18 & OpenFly   & 19.5\% & waterfront, grass and city \\
    env\_26 & OpenFly   & 19\%   & foggy mountains, 200--300\,m \\
    \bottomrule
  \end{tabular}
  \caption{Scenes of AirGoal-10k. Share of the test trajectories and the AirSim scene they were rendered in.}
  \label{tab:supp_scenes}
\end{table}

\subsection{Episode Generation}
\label{sec:supp_episodes}
For each of the six scenes, we generate 100 episodes and use the first 50, for 300 in total.
Start poses are waypoints of annotated AerialVLN or OpenFly flights that are at least 5\,m above ground and at least 8\,m apart.
The goal direction deviates from the initial heading by an angle drawn uniformly from $0^\circ$ to $85^\circ$ and is rotated arbitrarily around the heading.
A reference path turns from the initial heading toward this direction with a smoothstep profile, in steps of 5\,m with $\pm10\%$ jitter.
The start-to-goal distances are 45--80\,m, and about three quarters of them are 45--60\,m.
An episode is kept only if every segment of the reference path passes a depth-based obstacle check and the goal is at least 5\,m above ground.
In addition, the start and goal views must have a median depth of at least 10\,m, at most 10\% of pixels within 5\,m, and enough texture.
The goal image is rendered at the goal pose, and the goal position is used only to construct the episode and to compute the metrics.

\subsection{Execution, Stopping, and Metrics}
\label{sec:supp_execution}
The scenes run in the ComputerVision mode of AirSim, and each waypoint is executed by setting the camera pose.
The benchmark thus tests visual replanning and waypoint execution, not flight dynamics.
In closed loop, the CEM keeps 32 samples, 16 elites, and three rounds but draws every step from a Gaussian initialized with the action statistics of the training set.
It does not use anchor trajectories, whose first step always points straight ahead and would keep the drone from turning.
An episode starts with the start view repeated four times as context, as in the padding of \cref{sec:supp_schedule}.
The packaged scenes do not report collisions, so before each step we point a $64\times64$ depth camera along the planned segment and read its central window.
If the nearest surface in that window is closer than the segment length plus 1\,m, the step is a collision and the episode fails.

The stop rule computes LPIPS~\cite{zhang2018lpips} with an AlexNet backbone after center-cropping both images to a 4:3 aspect ratio and resizing them to $224\times224$.
We set its threshold on AirGoal-10k trajectories from env\_4, env\_10, and env\_14 by comparing every frame with the last frame.
At a threshold of 0.3, 86\% of the frames that trigger the rule lie within 20\,m of the last frame, against 53\% at 0.5.

Every method flies all 20 steps, and we record the distance to the goal and the LPIPS at each step.
SR and SPL truncate this record at the first step whose LPIPS is at most 0.3, counting from the second step, or keep it whole if the rule never fires.
OSR counts an episode as successful once the record enters the 20\,m radius at any step.
Truncation gives the same result as stopping online, because the flight before the stop is unchanged.
With $S_i\in\{0,1\}$ the success under the stop rule, $L_i$ the start-to-goal distance, and $P_i$ the path length flown until the stop,
\begin{equation}
  \mathrm{SR} = \frac{1}{M}\sum_{i=1}^{M} S_i, \qquad
  \mathrm{SPL} = \frac{1}{M}\sum_{i=1}^{M} S_i\,\frac{L_i}{\max(L_i, P_i)},
  \label{eq:supp_spl}
\end{equation}
where $M=300$ is the number of episodes.

\subsection{Timing}
\label{sec:supp_timing}
We measure the planning time per step on one otherwise idle RTX 4080 with test-set images.
Each method is timed over 200 cases after 10 warm-up cases, or over 10 cases for the generative world models.
The time includes image preprocessing and goal encoding but not simulator rendering.
Det.\ Baseline, UA-NWM, Det.\ Baseline + corr., and \method take 240, 261, 254, and 54\,ms per step, with standard deviations of 4--9\,ms.
The goal encoding can be cached within an episode, and without it the four methods take 224, 248, 240, and 40\,ms.

\subsection{Statistics}
\label{sec:supp_stats}
Each method runs once per episode, and we do not average over random seeds.
The generative world models are not deterministic in closed loop.
Two runs of NWM on the first 10 episodes of each scene differ by 6.6 points in OSR.
Paired by episode, \method succeeds in SR on 60 episodes where UA-NWM fails and fails on 10 where UA-NWM succeeds.
In OSR, the counts are 68 and 9.
Both differences are significant under a sign test ($p<0.0001$).
The same holds against Det.\ Baseline and against ViNT, the strongest policy ($p\le10^{-6}$ for both metrics).
Against Det.\ Baseline + corr., \method is significantly better in SR (47 against 20 episodes, $p=0.001$), but not in OSR (23 against 11, $p=0.058$).
Offline, a Wilcoxon signed-rank test over the 1{,}000 test cases gives $p<10^{-36}$ for the ATE of \method against UA-NWM.
Det.\ Baseline + corr.\ has a slightly but significantly lower ATE than \method ($p<10^{-4}$), consistent with \cref{tab:planning}.
Bootstrapping over episodes, the 95\% interval of SR has a half-width of about 5 points, $[21.0, 31.0]$ for \method.
Det.\ Baseline and UA-NWM are close.
In OSR, Det.\ Baseline succeeds alone on 13 episodes and UA-NWM on 17.

\section{Implementation of the Compared Methods}
\label{sec:supp_baselines}
This section details the compared methods of \cref{sec:exp_setup}.

\subsection{Common Settings}
\label{sec:supp_common}
We follow the baseline settings in Appendix D.1 of UA-NWM~\cite{zhu2026uanwm} and retrain all nine methods on the AirGoal-10k training split only.
The network bodies are the official implementations, and our adaptations change only the action head, the data loader, and the evaluation interface.
All methods use the action representation of UA-NWM, a 3D displacement and a heading change per step in the local frame.
Positions are in units of the 5\,m waypoint spacing.
All use four context frames and an eight-step horizon, and their ATE and RPE are computed by the same code.
The model sizes match UA-NWM, with a CDiT-B/2 backbone for NWM, MWM, and RAE-NWM.
NWM uses 25 diffusion steps, MWM 5 DDIM steps, RAE-NWM 50 Euler steps, and One-Step WM a single step.
The generative policies, NoMaD, FlowNav, and NaviBridger, use their default 10-step samplers.
Every world-model planner exposes the same scorer, which maps the context frames, the goal image, and the candidate actions to a cost.
Ranking applies this scorer to the given candidates, and standalone planning and closed-loop navigation call it through the CEM of \cref{sec:supp_offline,sec:supp_execution}.
Policies are selected by validation ATE, and world models use their final checkpoints.

\subsection{Per-Method Notes}
\label{sec:supp_permethod}
\paragraph{GNM, ViNT, and NoMaD.}
GNM and ViNT output $(x, y, z, \sin\psi, \cos\psi)$ per waypoint, and NoMaD denoises 3D displacements.
We set the heading of NoMaD to the direction of the next displacement, following the convention of the dataset.
All three use $96\times96$ inputs and an eight-step horizon.
During training, the goal image is drawn uniformly from the next eight frames.
We train each model for 300 epochs with the official optimizer settings.

\paragraph{FlowNav.}
FlowNav adds a frozen Depth Anything V2~\cite{yang2024depthanythingv2} (ViT-S) depth branch to the NoMaD architecture and replaces diffusion with conditional flow matching~\cite{lipman2023flowmatching} and 10 Euler steps.
It uses the official batch size of 512 and learning rate of $10^{-4}$.

\paragraph{NaviBridger.}
We use the variant with a CVAE prior and the NoMaD encoder.
The CVAE prior is trained first, for 300 epochs, and then a denoising diffusion bridge is trained with the official Karras denoiser and sampled with 10 Heun steps.
We use the continuous noise-level sampler of the official code, with noise levels uniform in $[0.002, 10]$, instead of the default discrete one.
It gave a lower validation error on AirGoal-10k.

\paragraph{NWM.}
NWM uses a CDiT-B/2 (195M) with the official VAE at $224\times224$, and its action embedding takes $(x, y, z, \psi)$.
It is trained with DDPM~\cite{ho2020ddpm} using a 1{,}000-step linear noise schedule, AdamW at a learning rate of $8\times10^{-5}$, EMA 0.9999, and bf16, for 100k updates of 64 samples.
At inference, it rolls out the eight steps autoregressively with 25 diffusion steps each, decoding and re-encoding every predicted frame.
In our rollout, each action is expressed in the body frame of the previous step, which matches the conditioning used in training.
The cost is the LPIPS between the predicted endpoint image and the goal image.

\paragraph{One-Step WM.}
We train the official 3D U-Net (176M) with shortcut flow matching from scratch, with one context frame at $128\times128$ and the Stable Diffusion v1.5 VAE.
It is trained for 50k updates of 64 samples.
It predicts the eight future frames in one forward pass.
Its official navigation system scores with a separately trained distance model that has no 3D version, so we use the same LPIPS cost as NWM.

\paragraph{RAE-NWM.}
RAE-NWM runs flow matching in the frozen DINOv2-B~\cite{oquab2024dinov2} feature space with a CDiT-B/2 and a DDT head of width 768 (223M parameters in total).
It is trained for 50k updates of 128 samples, the same number of samples as NWM, and uses 50 Euler steps at inference.
The cost is the mean patch-wise cosine distance between the predicted endpoint features and the goal features.

\paragraph{MWM.}
MWM starts from our NWM and applies the official action-conditioned consistency post-training with self-forcing (202M with the merged LoRA).
It uses LoRA~\cite{hu2022lora} of rank 64 on the adaLN modulation layers and trains for 4{,}500 steps, one pass over the training set.
The official few-step distillation is not released, so inference uses 5 DDIM~\cite{song2021ddim} steps with the same cost as NWM.

All nine methods are evaluated on all 1{,}000 offline test cases and all 300 closed-loop episodes.

\begin{table*}[!t]
  \centering
  \footnotesize
  \setlength{\tabcolsep}{4.5pt}
  \begin{tabular}{lcccccccccccc}
    \toprule
    \multirow{2}{*}{Methods} & \multicolumn{3}{c}{OSR$\uparrow$} & \multicolumn{3}{c}{SR$\uparrow$} & \multicolumn{5}{c}{Episodes by cause (of 300)} \\
    \cmidrule(lr){2-4}\cmidrule(lr){5-7}\cmidrule(lr){8-12}
    & 10\,m & 15\,m & 20\,m & 10\,m & 15\,m & 20\,m & Success$\uparrow$ & Not stopped & Early stop & Collision$\downarrow$ & Never reached$\downarrow$ \\
    \midrule
    \multicolumn{12}{c}{\emph{Policy-based Methods}} \\
    \midrule
    GNM         & 19.7 & 34.0 & 45.7 & 1.3 & 4.3 & 5.7  & 17 & 72 & 81 (48) & 40 & 90 \\
    ViNT        & 30.3 & 43.7 & 54.7 & 6.3 & 8.7 & 12.3 & 37 & 70 & 81 (57) & 38 & 74 \\
    NoMaD       & 24.3 & 38.0 & 50.7 & 2.0 & 5.0 & 9.0  & 27 & 75 & 81 (50) & 31 & 86 \\
    FlowNav     & 19.0 & 33.3 & 47.7 & 1.3 & 2.7 & 4.3  & 13 & 85 & 69 (45) & 30 & 103 \\
    NaviBridger & 17.0 & 28.7 & 41.0 & 1.0 & 2.3 & 5.3  & 16 & 66 & 72 (41) & 36 & 110 \\
    \midrule
    \multicolumn{12}{c}{\emph{Selection with World Models}} \\
    \midrule
    One-Step WM & 27.7 & 46.7 & 58.7 & 5.0 & 9.3 & 13.0 & 39 & 54 & 130 (83) & 35 & 42 \\
    Det.\ Baseline & 25.7 & 43.0 & 58.3 & 2.0 & 6.3 & 11.0 & 33 & 78 & 99 (64) & 27 & 63 \\
    UA-NWM      & 23.7 & 44.3 & 59.7 & 2.3 & 5.0 & 9.3  & 28 & 84 & 98 (67) & 35 & 55 \\
    \midrule
    \multicolumn{12}{c}{\emph{Correction with World Models (Ours)}} \\
    \midrule
    \rowcolor{gray!15} Det.\ Baseline + corr. & 45.0 & 63.0 & 75.3 & 4.3 & 9.7 & 17.0 & 51 & 110 & 93 (65) & 30 & 16 \\
    \rowcolor{gray!15} \method & \textbf{50.0} & \textbf{67.7} & \textbf{79.3} & \textbf{9.7} & \textbf{17.3} & \textbf{26.0} & \textbf{78} & 90 & 97 (70) & \textbf{20} & \textbf{15} \\
    \bottomrule
  \end{tabular}
  \caption{Closed-loop OSR and SR (\%) for goal radii of 10, 15, and 20\,m, and episodes grouped by the cause of the outcome at 20\,m.
    Not stopped: enters the radius but does not stop inside it. Early stop: stops before entering it, with the number that would enter it later in parentheses.
    Bold marks the best.}
  \label{tab:supp_radius}
\end{table*}

\section{Additional Quantitative Results}
\label{sec:supp_quant}
This section gives the full data behind the figures and tables of \cref{sec:exp}, with the closed-loop results at smaller goal radii and per scene.

\subsection{Goal Radius and Failure Causes}
\label{sec:supp_radius}
\Cref{tab:supp_radius} reports the closed-loop results at smaller goal radii and breaks the failures down by cause.
NWM, MWM, and RAE-NWM were evaluated on a separate machine, so we report only their totals in \cref{tab:online}.
Among the methods in \cref{tab:supp_radius}, \method has the highest OSR and SR at every radius, and its margin grows as the radius shrinks.
At 10\,m, its OSR is about twice that of UA-NWM.
The SR of every method falls below 10\% at 10\,m, so the stop rule limits all of them.

For the failure causes, we truncate each episode at the stop and assign it to the first matching cause.
An episode either succeeds, collides before entering the radius, enters it without stopping inside, stops before entering it, or never enters it.
Failing to reach the goal radius at all is a failure of planning itself.
It happens in 15 episodes for \method, against 55 for UA-NWM and 74--110 for the policies.
Of the 222 failures of \method, 90 enter the radius without stopping inside it, and 97 stop too early.
Without the stop, 70 of these 97 would have entered the radius later.

\subsection{Per-Scene Results}
\label{sec:supp_scene}
\Cref{tab:supp_scene} breaks the closed-loop results of \cref{tab:online} down by scene.
\method has the highest OSR in every scene, tied with Det.\ Baseline + corr.\ in env\_26.
In SR, it is the highest in four of the six scenes and tied in env\_26.
In env\_26, a foggy mountain scene seen from 200--300\,m, all four methods in \cref{tab:supp_scene} reach at most 2\% SR.
The views look alike, so the LPIPS stop rule fires too early (\cref{sec:supp_qual_fail}).

\begin{table}[!htbp]
  \centering
  \footnotesize
  \setlength{\tabcolsep}{2.4pt}
  \begin{tabular}{lcccccc}
    \toprule
    Methods & env\_4 & env\_10 & env\_14 & env\_16 & env\_18 & env\_26 \\
    \midrule
    \multicolumn{7}{c}{\emph{OSR}} \\
    \midrule
    Det.\ Baseline & 72 & 58 & 60 & 70 & 52 & 38 \\
    UA-NWM         & 78 & 48 & 58 & 66 & 60 & 48 \\
    \rowcolor{gray!15} Det.\ Baseline + corr. & 96 & 58 & 80 & 92 & 70 & \textbf{56} \\
    \rowcolor{gray!15} \method               & \textbf{98} & \textbf{66} & \textbf{88} & \textbf{94} & \textbf{74} & \textbf{56} \\
    \midrule
    \multicolumn{7}{c}{\emph{SR}} \\
    \midrule
    Det.\ Baseline & 22 & 12 & 14 & 14 & 4  & 0 \\
    UA-NWM         & 24 & 8  & 2  & 12 & 10 & 0 \\
    \rowcolor{gray!15} Det.\ Baseline + corr. & 42 & 18 & 10 & 14 & \textbf{16} & \textbf{2} \\
    \rowcolor{gray!15} \method               & \textbf{46} & \textbf{28} & \textbf{30} & \textbf{36} & 14 & \textbf{2} \\
    \bottomrule
  \end{tabular}
  \caption{Closed-loop OSR and SR (\%) per scene, 50 episodes each. Bold marks the best.}
  \label{tab:supp_scene}
\end{table}

\subsection{Sign Agreement of the Predicted Correction}
\label{sec:supp_direction}
\Cref{fig:direction} prints how often the predicted correction has the correct sign.
We shift the ground-truth endpoint of each test case laterally by 2 to 12\,m or rotate its heading by $5^\circ$ to $30^\circ$, to either side.
We then check whether the predicted lateral or heading correction has the sign of the required one.
\Cref{tab:supp_direction} gives the agreement for each offset.
The values in \cref{fig:direction}, 94.5\% and 95.5\%, cover offsets of at least 4\,m and $10^\circ$.
Over all nonzero offsets, the agreement is 91.9\% and 93.3\%.
The agreement increases with the offset, from about 80\% at the smallest offsets, and is nearly the same on both sides.

\begin{table}[!htbp]
  \centering
  \footnotesize
  \setlength{\tabcolsep}{4pt}
  \begin{tabular}{lcccccc}
    \toprule
    Lateral offset (m) & 2 & 4 & 6 & 8 & 10 & 12 \\
    \midrule
    Negative & 78.8 & 87.2 & 91.3 & 94.7 & 97.0 & 98.1 \\
    Positive & 79.0 & 89.0 & 93.7 & 96.3 & 98.1 & 99.2 \\
    \midrule
    Heading offset ($^\circ$) & 5 & 10 & 15 & 20 & 25 & 30 \\
    \midrule
    Negative & 82.6 & 91.0 & 93.9 & 96.0 & 97.4 & 98.4 \\
    Positive & 82.3 & 91.5 & 94.2 & 96.6 & 97.5 & 98.4 \\
    \bottomrule
  \end{tabular}
  \caption{Sign agreement (\%) of the predicted correction for each offset of the ground-truth endpoint, on the 1{,}000 test cases.}
  \label{tab:supp_direction}
\end{table}

\begin{figure*}[!t]
  \centering
  \includegraphics[width=\textwidth]{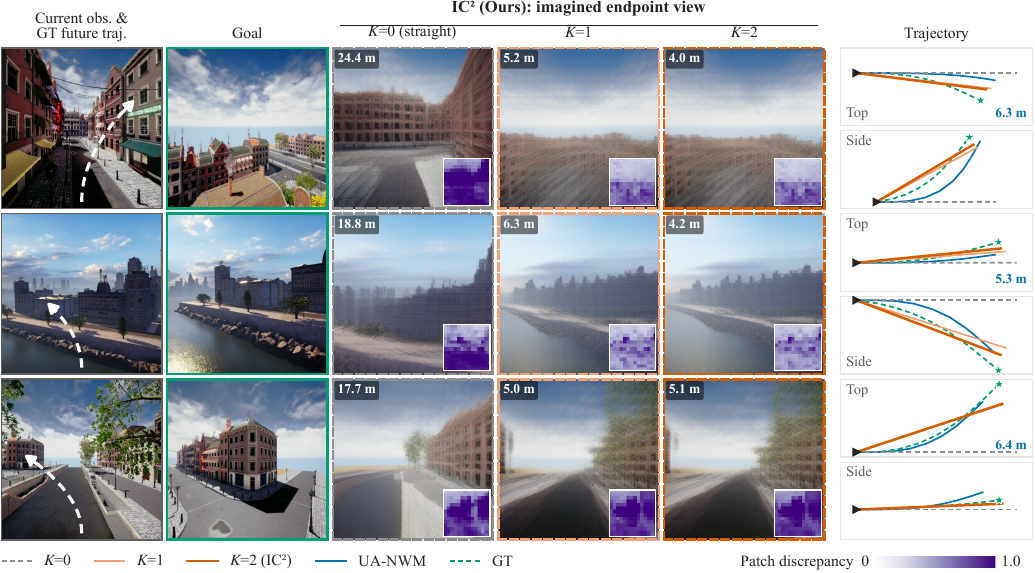}
  \caption{More correction examples on selected test cases, in the format of \cref{fig:correction}.
    The drone climbs over the roofs from a street (top), descends (middle), and turns left (bottom).
    Imagined features are decoded with RAEv2 for visualization only.}
  \label{fig:supp_corr}
\end{figure*}

\subsection{CEM Compute}
\label{sec:supp_cem}
\Cref{tab:supp_cem} gives the full data of \cref{fig:analysis}a.
Doubling the default budget of 96 rollouts to 192 lowers the ATE only to 1.230 for Det.\ Baseline and 1.200 for UA-NWM, while \method reaches 0.972 with 2 rollouts.

\begin{table}[!htbp]
  \centering
  \footnotesize
  \setlength{\tabcolsep}{4pt}
  \begin{tabular}{llccc}
    \toprule
    Scorer & $Q$ & 1 round & 2 rounds & 3 rounds \\
    \midrule
    Det.\ Baseline & 8  & 1.603 (8)  & 1.527 (16)  & 1.505 (24) \\
    Det.\ Baseline & 16 & 1.512 (16) & 1.434 (32)  & 1.368 (48) \\
    Det.\ Baseline & 32 & 1.466 (32) & 1.352 (64)  & 1.262 (96) \\
    Det.\ Baseline & 64 & 1.441 (64) & 1.311 (128) & 1.230 (192) \\
    \midrule
    UA-NWM & 8  & 1.588 (8)  & 1.506 (16)  & 1.488 (24) \\
    UA-NWM & 16 & 1.499 (16) & 1.408 (32)  & 1.334 (48) \\
    UA-NWM & 32 & 1.444 (32) & 1.321 (64)  & 1.222 (96) \\
    UA-NWM & 64 & 1.420 (64) & 1.279 (128) & 1.200 (192) \\
    \bottomrule
  \end{tabular}
  \caption{Standalone planning ATE of CEM with $Q$ samples and $Q/2$ elites per round. Rollouts per case in parentheses. The default in \cref{tab:planning} is $Q=32$ with three rounds.}
  \label{tab:supp_cem}
\end{table}

\subsection{Initial Trajectory}
\label{sec:supp_init}
\Cref{tab:supp_init} gives the full data of \cref{fig:analysis}b.
Starting from a NoMaD candidate, averaged over the 32 candidates of each case, the ATE drops from 1.779 to 0.980 after two corrections, against 0.972 from straight flight.
The correction thus does not depend on the straight-flight start.

\begin{table}[!htbp]
  \centering
  \footnotesize
  \begin{tabular}{ccc}
    \toprule
    $K$ & Straight flight & NoMaD candidate \\
    \midrule
    0 & 1.695 / 0.471 & 1.779 / 0.483 \\
    1 & 0.976 / 0.323 & 0.998 / 0.323 \\
    2 & \textbf{0.972} / 0.321 & 0.980 / 0.317 \\
    3 & 0.974 / 0.320 & 0.980 / 0.316 \\
    4 & 0.976 / 0.320 & 0.983 / 0.316 \\
    \bottomrule
  \end{tabular}
  \caption{Test ATE / RPE after $K$ corrections, starting from straight flight or from a NoMaD candidate (mean over the 32 candidates of each case). Bold marks the lowest ATE.}
  \label{tab:supp_init}
\end{table}

\begin{figure*}[!t]
  \centering
  \includegraphics[width=\textwidth]{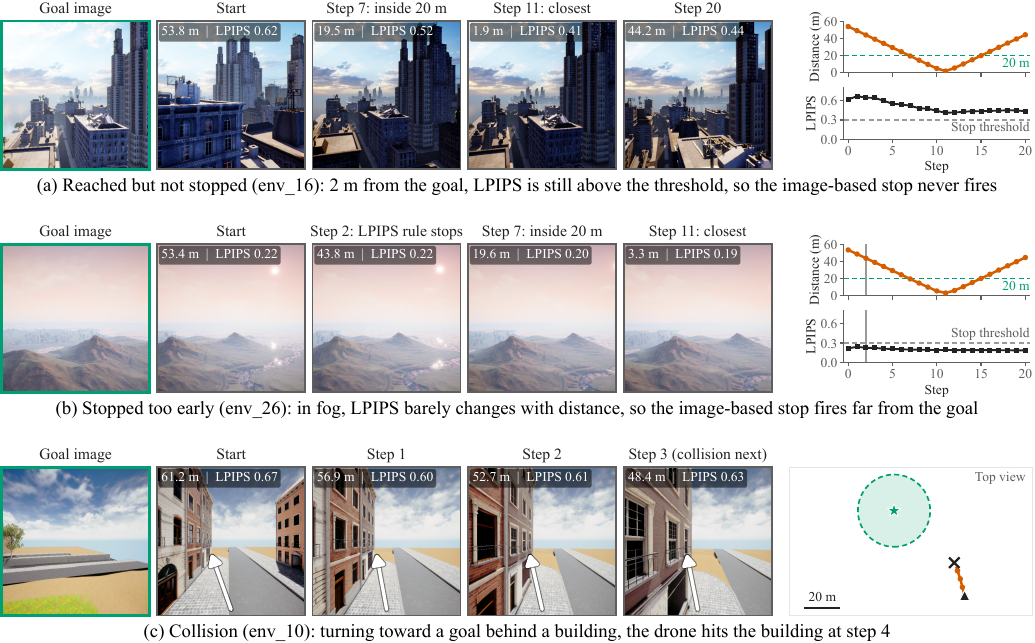}
  \caption{Failure cases of \method on selected episodes.
    Curves and numbers come from the recorded runs, and views from re-running the episodes.}
  \label{fig:supp_fail}
\end{figure*}

\subsection{Goal Deviation}
\label{sec:supp_theta}
\Cref{tab:supp_theta} gives the OSR of each group in \cref{fig:analysis}c for all methods.
The three groups have similar mean start-to-goal distances (57.5, 57.7, and 54.5\,m), so they differ mainly in the required turn.
Each group has about 100 episodes, so one episode corresponds to about one percentage point.
In the large group, \method reaches 70.2\%, the selection-based planners 29.8--42.6\%, and the policies 5.3--19.1\%.
In the small group, where the goal lies almost straight ahead, ViNT reaches 94.7\%, \method 88.3\%, and the selection-based planners 78.7--85.1\%.

The group-wise comparison separates progress along the initial heading from navigation that requires a turn.
All groups use the same planners, waypoint spacing, planning horizon, and step budget.
We group the completed episodes without tuning the planners for each group.
Because the metric is OSR, the comparison measures whether the path reaches the goal region, independently of the shared stop rule.
A strong result in the small-deviation group can therefore reflect the straight-flight initialization.
The large-deviation group instead tests whether a planner changes direction to reach goals away from its initial heading.

\raggedbottom
\begin{table}[!htbp]
  \centering
  \footnotesize
  \renewcommand{\arraystretch}{1.35}
  \setlength{\tabcolsep}{3pt}
  \begin{tabular}{lcccc}
    \toprule
    Methods & \shortstack{Small (94)\\$0$--$30^\circ$} & \shortstack{Medium (112)\\$30$--$60^\circ$} & \shortstack{Large (94)\\$60$--$90^\circ$} & \shortstack{All\\(300)} \\
    \midrule
    GNM         & 76.6 & 42.0 & 19.1 & 45.7 \\
    ViNT        & \textbf{94.7} & 62.5 & 5.3  & 54.7 \\
    NoMaD       & 84.0 & 53.6 & 13.8 & 50.7 \\
    FlowNav     & 86.2 & 43.8 & 13.8 & 47.7 \\
    NaviBridger & 76.6 & 39.3 & 7.4  & 41.0 \\
    \midrule
    NWM            & 85.1 & 73.2 & 42.6 & 67.3 \\
    One-Step WM    & 80.9 & 63.4 & 30.9 & 58.7 \\
    MWM            & 84.0 & 62.5 & 29.8 & 59.0 \\
    RAE-NWM        & 78.7 & 64.3 & 31.9 & 58.7 \\
    Det.\ Baseline & 81.9 & 62.5 & 29.8 & 58.3 \\
    UA-NWM         & 83.0 & 62.5 & 33.0 & 59.7 \\
    \midrule
    \rowcolor{gray!15} Det.\ Baseline + corr. & 80.9 & 75.9 & 69.1 & 75.3 \\
    \rowcolor{gray!15} \method, $K=2$         & 88.3 & \textbf{79.5} & \textbf{70.2} & \textbf{79.3} \\
    \method, $K=1$ & 92.6 & 76.8 & 68.1 & 79.0 \\
    \method, $K=3$ & 91.5 & 77.7 & 67.0 & 78.7 \\
    \method, $K=4$ & 86.2 & 78.6 & 69.1 & 78.0 \\
    \bottomrule
  \end{tabular}
  \caption{Closed-loop OSR (\%) by goal deviation. Episode counts are in parentheses; $K=2$ is the default. Bold marks the best.}
  \label{tab:supp_theta}
\end{table}

\subsection{Ablation Details}
\label{sec:supp_ablation}
This subsection gives the data behind the oscillation noted in \cref{sec:exp_ablation}.
\Cref{tab:supp_onpolicy} shows the test ATE after $K$ corrections with and without on-policy correction.
Without it, the second correction already raises the ATE, and further corrections oscillate.
With it, the ATE stays almost constant from the first correction on.

\begin{table}[!htbp]
  \centering
  \footnotesize
  \begin{tabular}{lcccc}
    \toprule
    Comparator & $K=1$ & $K=2$ & $K=3$ & $K=4$ \\
    \midrule
    \method                     & 0.976 & 0.972 & 0.974 & 0.976 \\
    w/o on-policy correction    & 0.985 & 1.036 & 1.007 & 1.052 \\
    \bottomrule
  \end{tabular}
  \caption{Test ATE after $K$ corrections from straight flight, with and without on-policy correction during training.}
  \label{tab:supp_onpolicy}
\end{table}

\section{Additional Qualitative Results}
\label{sec:supp_qual}
We select representative cases, not unusually poor UA-NWM outcomes.
Videos on our \href{https://honghongres.github.io/ic2/}{project page} compare four closed-loop episodes of \method and UA-NWM side by side.

\subsection{Closed-Loop Episode}
\label{sec:supp_qual_online}
In the episode of \cref{fig:closedloop}, UA-NWM passes above the goal.
On large turns, passing the goal at the wrong height is a frequent failure mode of UA-NWM.
In more than half of the episodes with turns of at least $60^\circ$ in which UA-NWM fails without a collision, its path comes within 20\,m of the goal horizontally.
We render the views by re-running the episode with the same planners.
The re-run stays within 1.0\,m of the recorded positions for \method and 6.1\,m for UA-NWM, and the outcome is the same.

\subsection{Correction Examples}
\label{sec:supp_qual_corr}
\Cref{fig:supp_corr} shows three more test cases in the format of \cref{fig:correction}.
In the first and the last case, one correction already brings the imagined endpoint to the goal, and the second changes little.
These are ordinary cases, in which the endpoint of UA-NWM is 1.1--2.3\,m farther from the ground truth than that of \method.

\subsection{Failure Cases}
\label{sec:supp_qual_fail}
\Cref{fig:supp_fail} shows three failures of \method.
In (a) and (b), the trajectory reaches the goal, and the failure comes from the shared LPIPS stop rule.
In (a), the drone passes within 2\,m of the goal, but the LPIPS never reaches the threshold.
In (b), fog keeps the LPIPS below the threshold from the start, so the rule fires at step 2, far from the goal.
In (c), the drone turns toward a goal behind a building in env\_10 and hits it at step 4.
\method has no explicit obstacle avoidance (\cref{sec:supp_limitations}).

These cases distinguish failures of stopping from failures along the path.
Reaching the goal region and stopping there are separate decisions, while collision avoidance constrains the path taken between observations.
A lower endpoint error by itself does not ensure that either requirement is met.

\section{Limitations and Future Work}
\label{sec:supp_limitations}
\method has the highest SR, OSR, and SPL among the compared methods, but its SR remains low in absolute terms (\cref{tab:online}).
For \method and the other world-model planners, most failures are failures to stop at the goal rather than to reach it.
For \method, 84\% of the failed episodes stop too early or fail to stop inside the goal radius (\cref{sec:supp_radius}).

\newpage
\paragraph{Limitations.}
First, \method decides where to move but not when to stop.
Like every compared method, it relies on the shared LPIPS stop rule, which fails in two ways.
The rule does not fire when the view near the goal still differs from the goal image (\cref{fig:supp_fail}a).
It fires too early when the views look alike from the start (\cref{fig:supp_fail}b).
Second, \method has no explicit obstacle avoidance.
The correction moves the trajectory toward the goal regardless of what lies in between, as in \cref{fig:supp_fail}c.
Third, scenes with repetitive appearance are hard for every method.
In env\_26, foggy mountains seen from 200--300\,m, \method and Det.\ Baseline have their lowest OSR, and all four methods in \cref{tab:supp_scene} reach at most 2\% SR.
Fourth, we evaluate only on aerial data, and the closed-loop benchmark executes waypoints by setting the camera pose, without flight dynamics (\cref{sec:supp_execution}).
We have not yet tested \method on a real drone.
The splits of AirGoal-10k share the same scenes and differ in their start states.
Our closed-loop episodes use these scenes too, so generalization to unseen scenes is untested.
Each method is also run only once per episode (\cref{sec:supp_stats}).

\paragraph{Future work.}
The comparator already compares the imagined endpoint with the goal, so it could also predict whether the goal has been reached, trained with the same pose supervision.
Coupling the correction with a depth-based local planner that tracks the corrected waypoints could add obstacle avoidance.

\end{document}